\documentclass[letterpaper]{article} 
\usepackage{aaai2027}
\usepackage[hyphens]{url}  
\usepackage{graphicx} 
\usepackage{natbib}  
\usepackage{caption} 
\usepackage{booktabs}
\usepackage{amssymb}
\usepackage{tikz}
\usetikzlibrary{positioning,arrows.meta,fit}
\nocopyright
\title{How Can Existing Lab Instruments Become Self-Driving?\\A First Look at KVM-Based Computer-Use Agents}

\author{
    Masatoshi Hanai\textsuperscript{\rm 1},
    Ryo Ishikawa\textsuperscript{\rm 1},
    Taichi Kusumi\textsuperscript{\rm 1},
    Yuta Suzuki\textsuperscript{\rm 2}, \\
    Masaki Adachi\textsuperscript{\rm 2}, 
    Toshihiro Hanawa\textsuperscript{\rm 1},
    Toyotaro Suzumura\textsuperscript{\rm 1}
}

\affiliations{
    \textsuperscript{\rm 1}The University of Tokyo, 
    \textsuperscript{\rm 2}Toyota Motor Corporation 
    \\
    hanai@ds.itc.u-tokyo.ac.jp
}

\begin{document}

\maketitle

\begin{abstract}
Self-driving laboratories aim to accelerate scientific discovery by letting AI plan and run experiments in a closed loop, which requires every instrument to be controllable by software. Existing laboratories often fall short of this requirement, because many of their instruments are operated only through a GUI for human use. The instrument PC, which runs the GUI, is kept offline and cannot accept additional software. In this work, we explore computer-use agents that operate an instrument PC entirely from outside through an IP-KVM (keyboard, video, mouse). Because the agent only observes the HDMI output and sends USB keyboard and mouse events, nothing is installed on the instrument PC. To evaluate these agents, a large language model (LLM) generates tasks from software manuals, and an LLM judge decides from the recorded actions and screens whether each run succeeds. Our preliminary evaluation covers 459 basic tasks, each a single documented operation, in three applications (Gatan Microscopy Suite, PPMS MultiVu, and Micro-Manager). Even with no skills or instrument-specific tools, a bare model already succeeds on more than 90\,\% of these basic tasks in every application (Claude Opus 5.5: 94.2--96.8\,\%; GLM-5.3-Flash: 64.6--84.9\,\%). These early results show that basic operation is already accurate, due to the agent's capability in computer use and its sufficient scientific knowledge. The remaining challenges are high-level tasks, the cost of a run, safety, and live instruments with real-time operation.
\end{abstract}

\section{Introduction}

Self-driving laboratories aim to accelerate scientific discovery by letting AI plan and run experiments in a closed loop \citep{abolhasani2023rise}. Recent systems range from mobile robotic chemists \citep{burger2020mobile} and autonomous synthesis laboratories \citep{szymanski2023alab} to large language model (LLM) agents that plan and run experiments through tool calls \citep{boiko2023coscientist,bran2024chemcrow}. These systems rest on one requirement: every instrument in the loop must be controllable by software. They therefore use instruments that provide an API, either natively or after modification.

\begin{figure*}[t]
\centering
\includegraphics[width=0.72\textwidth]{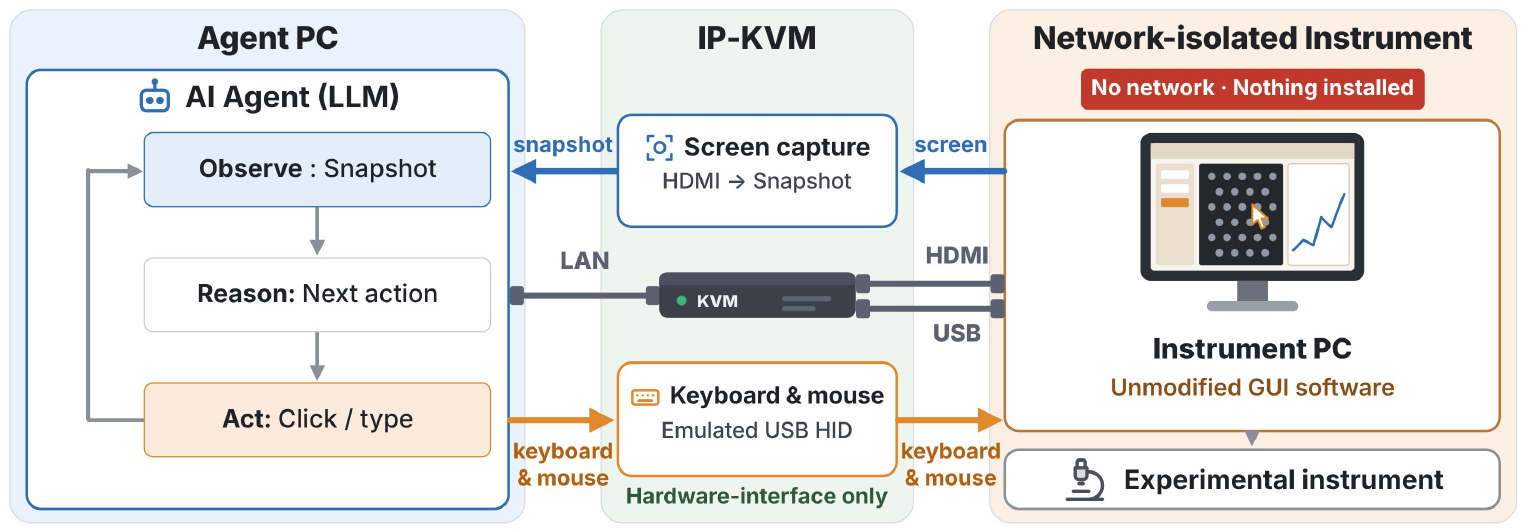}
\caption{The agent accesses the instrument PC only through the IP-KVM. Nothing is installed on the instrument PC, and it is not connected to any network.}
\label{fig:arch}
\end{figure*}

Existing laboratories often fall short of this requirement, because their instruments were designed for human operators. Many of them, such as electron microscopes and magnetometers, are controlled through a graphical user interface (GUI) on a dedicated computer, the \emph{instrument PC}, with no interface for external programs. Nor is the instrument PC easy to change. It is typically kept offline and closed to additional software, to protect the instrument and to keep the vendor-supported configuration. What remains is the interface built for people: a screen, a keyboard, and a mouse.

Existing approaches do not work through this interface alone: both the tools that operate instruments and the benchmarks that evaluate agents assume access to the instrument PC itself. Laboratory automation tools control an instrument through a driver, an API, or a companion server connected to the instrument PC \citep{tom2024sdlreview}. A locked-down, offline instrument PC typically permits none of these. Computer-use agents remove the need for an API, because they read screenshots and send keyboard and mouse events \citep{qin2025uitars}, and some target instrument software \citep{zou2026labosbench,deng2026owlauraid}. However, these agents typically run on the machine they control or connect to it over the network, so they still require installed software or a network connection. Evaluation faces the same obstacle. Benchmarks for computer-use agents check success by reading the internal state of the controlled machine \citep{xie2024osworld,bonatti2024waa}, which an offline instrument PC does not expose. Their task sets are also written by hand and must be rebuilt for each application, so they do not scale to the many applications found in laboratories. Supplementary~A compares the related work in detail.

In this work, we explore computer-use agents that operate an instrument PC entirely from outside, through an IP-KVM, a hardware device that carries keyboard, video, and mouse over IP. The IP-KVM connects to the PC's HDMI and USB ports, and the agent connects to the IP-KVM over the network. The agent therefore observes only the video output and sends only keyboard and mouse events. Nothing is installed on the instrument PC, and the PC itself stays offline. We evaluate the agent from the same external recordings. An LLM judge decides whether each run succeeds from the recorded actions and screens, without reading the PC's internal state. The tasks and their success criteria are generated by an LLM from the software manuals, so a new application needs no hand-written task set. As a first step, we evaluate \emph{bare} models: models given no skills, instrument-specific tools, or written procedures. This gives a baseline before any instrument-specific support is added. In a preliminary evaluation on 459 basic tasks in three applications (Gatan Microscopy Suite, PPMS MultiVu, and Micro-Manager), a bare model already succeeds on more than 90\,\% of the tasks in every application (Claude Opus 5.5: 94.2--96.8\,\%; GLM-5.3-Flash: 64.6--84.9\,\%). These early results show that basic operation is already accurate, due to the agent's capability in computer use and its sufficient scientific knowledge. The remaining challenges are high-level tasks, the cost of a run, safety, and live instruments with real-time operation.

Our contributions are as follows:
\begin{itemize}
  \item \textbf{KVM-based operation:} a computer-use agent operates real instrument software on an offline instrument PC through an IP-KVM alone.
  \item \textbf{Document-driven evaluation:} an LLM generates tasks from software manuals, and an LLM judge decides success from external recordings.
  \item \textbf{Preliminary results and open challenges:} success rates of two bare models on 459 basic tasks in three applications, and the challenges that remain.
\end{itemize}

\section{KVM-Based Instrument Operation}

In our approach, the agent operates the instrument PC in the same way as a human operator: by watching its screen and using its keyboard and mouse. The difference is that the agent does so from another machine, through an IP-KVM (Figure~\ref{fig:arch}), so the instrument PC stays exactly as it is.

\paragraph{Connection.} The IP-KVM is cabled to the instrument PC by HDMI, which carries the PC's video out, and by USB, which carries keyboard and mouse input in. To the instrument PC, the IP-KVM is therefore an ordinary monitor, keyboard, and mouse, so nothing needs to be installed on it. The IP-KVM's other connection is to the laboratory network, which it shares with the agent PC, the machine that runs the agent. The instrument PC itself is not on any network: everything the agent sees and does passes through those two cables.

\paragraph{Agent loop.} The agent follows the usual loop of a computer-use agent: it observes a screenshot, decides on an action such as a click, a drag, or typed text, and receives a fresh screenshot in return. Besides acting, it can wait, read documentation, and search the web. The agent receives the task with its starting state and success criteria. A run ends when the agent submits a final report, which includes its own assessment of whether the task succeeded, or when it reaches the time limit. The instrument's safety rules are also given to the agent, but only as instructions: nothing outside the model checks an action before it is sent. We return to this gap in the Discussion. Supplementary~B gives the implementation.

\begin{table*}[t]
\centering
\footnotesize
\begin{tabular}{llrlrrr}
\toprule
 & & & & & \multicolumn{2}{c}{Number of runs} \\
\cmidrule(lr){6-7}
Application & Instrument & Tasks & Computer-Use Agent & Success (\%) & Success & Failure \\
\midrule
Gatan Microscopy Suite 3.6 & electron microscope & 294 & Claude Opus 5.5 & 94.2 & 277 & 17 \\
 & & & GLM-5.3-Flash & 64.6 & 190 & 104 \\
\addlinespace
PPMS MultiVu 1.6.0.5 & physical property measurement & 93 & Claude Opus 5.5 & 96.8 & 90 & 3 \\
 & & & GLM-5.3-Flash & 84.9 & 79 & 14 \\
\addlinespace
Micro-Manager 2.0.3 & optical microscope & 72 & Claude Opus 5.5 & 95.8 & 69 & 3 \\
 & & & GLM-5.3-Flash & 83.3 & 60 & 12 \\
\bottomrule
\end{tabular}
\caption{Setup and overall results. Each agent attempts every basic task once, with no instrument attached.}
\label{tab:results}
\end{table*}

\begin{figure*}[t]
\centering
\includegraphics[width=.85\textwidth]{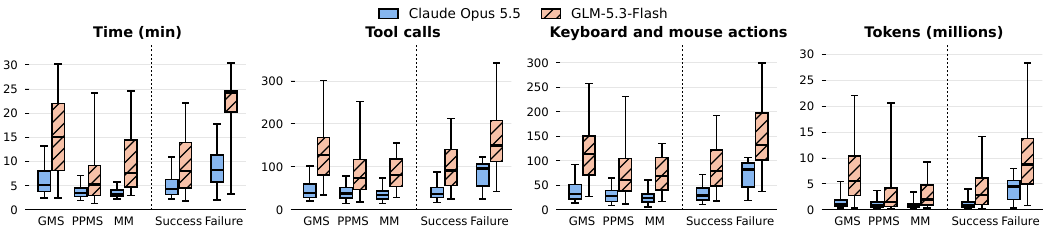}
\caption{Cost of one run. Each box spans the quartiles of the runs, the line is the median, and the whiskers reach the 5th and 95th percentiles. The left three groups are the applications (GMS: Gatan Microscopy Suite; PPMS: PPMS MultiVu; MM: Micro-Manager). The right two are the successes and the failures over all applications. Tokens are input and output tokens together.}
\label{fig:cost}
\end{figure*}

\section{Evaluation Framework}

The evaluation framework is designed around one goal and one constraint. 

The goal is scalability: laboratories hold many different instruments, and each should be evaluated broadly, under a common protocol, and with little effort from experts. To this end, an LLM generates the tasks from each instrument's manuals, so that the task set follows the documented functions and is produced in the same way for every instrument. An LLM judge then decides the outcome of each run, so that expert review is needed only as a complementary final check, not as the basis of the evaluation.

The constraint comes from the IP-KVM: the internal state of the instrument PC cannot be read, so the screen is the only evidence of a result. Each run is therefore recorded from outside the PC and judged afterwards from this recording alone, which holds the agent's actions, messages, and screenshots.

\paragraph{Tasks from manuals.} An LLM reads each manual to find the functions of the software, and it writes one task for each function. For each task, it also writes a success criterion and rates the difficulty as easy, medium, or hard. The difficulty sets the time limit of a run (we set 20, 24, and 30 minutes for easy, medium, and hard tasks in this evaluation). Supplementary~C shows examples of the generated tasks.

Three rules shape the tasks. First, a task states only the goal, so that finding the way is part of the task. Second, the criterion must be something that the screen can show, such as a displayed value or a saved file listed in a folder. Third, a task must not involve an operation that could endanger the instrument or people, such as high voltage, vacuum, cryogens, or large field changes. Note that, in this evaluation, we exclude every task that involves the instrument hardware and leave such tasks for future work.

\paragraph{LLM judge.} Deciding whether a run succeeded normally takes an expert who knows the instrument's software, which does not scale to many instruments and thousands of runs. An LLM judge therefore makes this decision from the recording, following the LLM-as-a-judge approach \citep{zheng2023judging}. The key idea is that the judge trusts only what the screenshots show. It does not rely on the agent's own report. For efficiency, the judge first judges a run from a few screenshots. When these are not enough to decide, it examines the screenshots of the whole run.

\section{Preliminary Evaluation}

Table~\ref{tab:results} summarizes the setup. We use three applications, each for a different kind of instrument, on offline PCs with no instrument attached. From their manuals, Claude Opus 5.5 generates 459 basic tasks. Three models judge the runs: Claude Opus 5.5, Claude Fable 5.2, and DeepSeek-V4.1-Flash. The success rates differ by up to 6.1\,\% across judges, while the overall performance trends remain consistent. We discuss the results of Claude Opus 5.5 below. Supplementary~E gives the results of each judge.

Table~\ref{tab:results} shows the success rates. Claude Opus 5.5 (Claude below) succeeds on 94.2--96.8\,\% of the basic tasks in the three applications, and GLM-5.3-Flash (GLM below) on 64.6--84.9\,\%. The success rate thus depends on the capability of the model. Claude has high general capability, both in computer use and in scientific knowledge. We consider that this capability is enough to operate specialized software with no skills or instrument-specific tools.

Figure~\ref{fig:cost} shows the cost of a run. A median Claude run takes a few minutes, around 30 keyboard and mouse actions, and around a million tokens. A median GLM run takes more than twice as long and uses around three times as many actions. For both models, a failed run uses around twice as many actions as a successful one. A basic task is a single operation, but a run takes tens of actions. This suggests that an agent spends most of a run on finding how to do the task.

\begin{figure*}[t]
\centering
\includegraphics[width=.85\textwidth]{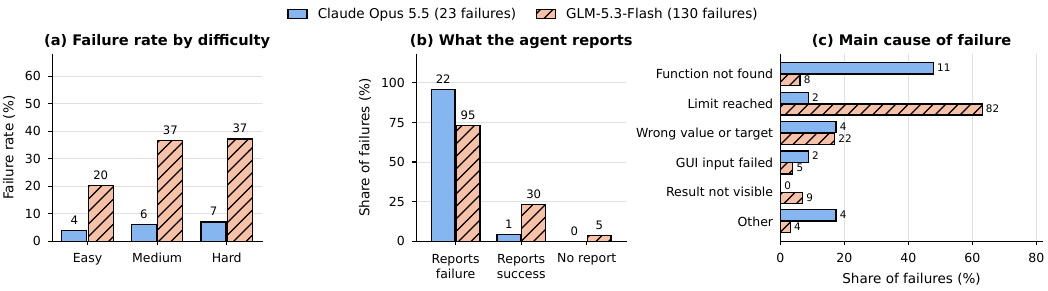}
\caption{Breakdown of failures. (a) Failure rate by the difficulty that the LLM assigned to each task. (b) What the agent itself reports for the runs that the judge counts as failures; the numbers are runs. (c) Main cause of each failure, with the number of runs.}
\label{fig:failures}
\end{figure*}

\paragraph{Breakdown of failures.} We examine the 23 failures of Claude and the 130 failures of GLM (Figure~\ref{fig:failures}).

Figure~\ref{fig:failures}a shows the failure rate by task difficulty. From easy to hard tasks, the failure rate roughly doubles for both models. The difficulty that the LLM rated thus agrees with the difficulty for the agents.

Figure~\ref{fig:failures}b shows what the agent reports at the end of a failed run. Claude reports 22 of its 23 failures as failures. GLM reports 30 of its 130 failures as successes. This suggests that the report of a less capable model cannot be trusted.

Figure~\ref{fig:failures}c shows the main cause of each failure. Claude most often does not find the function that it needs, in 11 of its 23 failures. Six of the 11 come from one specific function, Group Save in Gatan Microscopy Suite. GLM most often reaches the time limit, in 82 of its 130 failures. The two models thus fail in different ways: Claude fails when a function is hard to find, and GLM fails when it runs out of time.

\section{Discussion and Open Challenges}

The results show what is solved, and what remains, in turning an existing instrument into a self-driving one.

\paragraph{From basic operations to high-level tasks.} Accuracy on basic operations is high enough to move on to high-level tasks. A high-end bare model, with no instrument-specific support, succeeds on more than 90\,\% of the tasks in every application, and a cheaper model on 65--85\,\%. Each of the tasks in this work is one documented operation, whereas a real experiment starts from a request stated in the experiment's terms, not the software's. Turning such a request into a sequence of instrument operations is a challenge of its own.

In a sequence, the failures of single operations add up. For example, assuming independent operations with a success probability of 95\,\%, the probability of completing 20 consecutive operations without failure is only 36\,\%. A high-level task therefore needs the agent to detect a failed operation and to recover from it. Claude reports 22 of its 23 failures as failures, which provides a promising basis for error recovery.

\paragraph{From accuracy to cost.} Beyond accuracy, the evaluation shows that the cost of a run is an issue. GLM takes more than twice as long as Claude for a run and uses around three times as many actions. A failed run uses around twice as many actions as a successful run. Mechanisms that reduce this cost are needed, and we see two.

The first is to learn from the agent's own runs. Every run records the actions that the agent tried and what the screen showed in response. If the agent turns these records into procedures, such as where a function is and which steps reach it, later runs can skip the trial and error.

The second is to learn from human experts. Existing instruments are already operated by experts. The same IP-KVM can record an expert's operation: the screens that the expert saw, and the keyboard and mouse input that the expert gave. The agent can then follow what the expert did instead of searching for it.

\paragraph{Safety needs a gate outside the agent.} An agent that works through an IP-KVM can do everything that a human operator can do. The instrument PC cannot tell whether a person or an agent is using its keyboard and mouse. A mistake by the agent, or an attack on it, can therefore do serious harm. For example, in one of our runs, GLM typed text into the wrong window and overwrote the microscope's active configuration file.

A deterministic gate that is independent of the agent is therefore indispensable. Writing the safety rules into the agent's prompt is not enough, because the model may not follow them. Building such a gate for an IP-KVM is an open problem. A click or a keystroke is a basic, general-purpose operation. It is inherently hard to judge whether a single click or keystroke is dangerous.

\paragraph{Live instruments and real-time computer-use agents.} No live instrument has been operated yet. The tasks are basic operations of the software, derived from its documentation, and tasks that involve the instrument hardware are excluded. The gate must be in place before an instrument is attached.

Current computer-use agents work from snapshots, and they are too slow for real-time control of an instrument. The agent sees a screenshot, acts, and sees the next one. Some operations, however, need continuous adjustment while the operator watches the result. For example, in transmission electron microscopy, an operator searches for a region to observe and corrects aberrations by tuning continuously for each sample and environment.

\section{Conclusion}

We presented a way to operate existing lab instruments with a computer-use agent. The agent works through an IP-KVM, so nothing is installed on the instrument PC. We evaluated two bare models on 459 basic tasks generated from the manuals of three applications. Claude Opus 5.5 succeeded on more than 90\,\% of the tasks, and GLM-5.3-Flash on 65--85\,\%. These results show that basic operation is already accurate, due to the agent's capability in computer use and its sufficient scientific knowledge. The remaining challenges are high-level tasks, the cost of a run, safety, and live instruments with real-time operation. Our long-term goal is to make existing scientific infrastructure accessible to autonomous research systems, without requiring instruments to be redesigned for automation.

\section*{Acknowledgments}
In this work, we used ARIM-mdx data system~\cite{hanai2024arim}.
This work was supported by ARIM Japan, JST ARiSE (JPMJAR2627, JPMJAR2628), FOREST (JPMJFR2033), and BOOST (JPMJBS2418), JSPS KAKENHI (24H00373, 25K21694), and MEXT as ``Developing a Research Data Ecosystem for the Promotion of Data-Driven Science''.
\bibliography{references}

@article{boiko2023coscientist,
  author = {Boiko, Daniil A. and MacKnight, Robert and Kline, Ben and Gomes, Gabe},
  doi = {10.1038/s41586-023-06792-0},
  journal = {Nature},
  number = {7992},
  pages = {570--578},
  title = {Autonomous Chemical Research with Large Language Models},
  volume = {624},
  year = {2023}
}

@article{bran2024chemcrow,
  author = {{M. Bran}, Andres and Cox, Sam and Schilter, Oliver and Baldassari, Carlo and White, Andrew D. and Schwaller, Philippe},
  doi = {10.1038/s42256-024-00832-8},
  journal = {Nature Machine Intelligence},
  number = {5},
  pages = {525--535},
  title = {Augmenting Large Language Models with Chemistry Tools},
  volume = {6},
  year = {2024}
}

@article{szymanski2023alab,
  author = {Szymanski, Nathan J. and Rendy, Bernardus and Fei, Yuxing and Kumar, Rishi E. and He, Tanjin and Milsted, David and McDermott, Matthew J. and Gallant, Max and Cubuk, Ekin Dogus and Merchant, Amil and Kim, Haegyeom and Jain, Anubhav and Bartel, Christopher J. and Persson, Kristin and Zeng, Yan and Ceder, Gerbrand},
  doi = {10.1038/s41586-023-06734-w},
  journal = {Nature},
  number = {7990},
  pages = {86--91},
  title = {An Autonomous Laboratory for the Accelerated Synthesis of Inorganic Materials},
  volume = {624},
  year = {2023}
}

@article{burger2020mobile,
  author = {Burger, Benjamin and Maffettone, Phillip M. and Gusev, Vladimir V. and Aitchison, Catherine M. and Bai, Yang and Wang, Xiaoyan and Li, Xiaobo and Alston, Ben M. and Li, Buyi and Clowes, Rob and Rankin, Nicola and Harris, Brandon and Sprick, Reiner Sebastian and Cooper, Andrew I.},
  doi = {10.1038/s41586-020-2442-2},
  journal = {Nature},
  number = {7815},
  pages = {237--241},
  title = {A Mobile Robotic Chemist},
  volume = {583},
  year = {2020}
}

@article{abolhasani2023rise,
  author = {Abolhasani, Milad and Kumacheva, Eugenia},
  doi = {10.1038/s44160-022-00231-0},
  journal = {Nature Synthesis},
  number = {6},
  pages = {483--492},
  title = {The Rise of Self-Driving Labs in Chemical and Materials Sciences},
  volume = {2},
  year = {2023}
}

@inproceedings{xie2024osworld,
  author = {Xie, Tianbao and Zhang, Danyang and Chen, Jixuan and Li, Xiaochuan and Zhao, Siheng and Cao, Ruisheng and Hua, Toh Jing and Cheng, Zhoujun and Shin, Dongchan and Lei, Fangyu and Liu, Yitao and Xu, Yiheng and Zhou, Shuyan and Savarese, Silvio and Xiong, Caiming and Zhong, Victor and Yu, Tao},
  booktitle = {NeurIPS 2024},
  title = {{OSWorld}: Benchmarking Multimodal Agents for Open-Ended Tasks in Real Computer Environments},
  year = {2024}
}

@article{zou2026labosbench,
  author = {Zou, Anqi and Deng, Han and Zhang, Chengyu and Hu, Junquan and Wang, Yu and Xing, Yuxiang and Zhang, Aokai and Zhang, Hanling and Liu, Zhaoyang and Fei, Ben and Wang, Zhihui and Ouyang, Wanli},
  journal = {arXiv preprint arXiv:2606.16802},
  title = {{LabOSBench}: Benchmarking Computer Use Agents towards Scientific Instrument Control},
  year = {2026}
}

@inproceedings{bigham2026hidagent,
  author = {Bigham, Jeffrey P.},
  booktitle = {UIST 2026},
  title = {{HIDAgent}: A Platform-Agnostic Hardware Bridge for Personal Computer Use Agents},
  year = {2026}
}

@article{mandal2025aila,
  author = {Mandal, Indrajeet and Soni, Jitendra and Zaki, Mohd and Smedskjaer, Morten M. and Wondraczek, Katrin and Wondraczek, Lothar and Gosvami, Nitya Nand and Krishnan, N. M. Anoop},
  doi = {10.1038/s41467-025-64105-7},
  journal = {Nature Communications},
  number = {1},
  pages = {9104},
  title = {Evaluating Large Language Model Agents for Automation of Atomic Force Microscopy},
  volume = {16},
  year = {2025}
}

@article{wall2025temagent,
  author = {Wall, Morgan K. and Pattison, Alexander J. and Barnard, Edward S. and Ribet, Stephanie M. and Ercius, Peter},
  doi = {10.1038/s41524-026-02103-z},
  journal = {npj Computational Materials},
  number = {1},
  pages = {316},
  title = {{TEM} Agent: Enhancing Transmission Electron Microscopy with Modern {AI} Tools},
  volume = {12},
  year = {2026}
}

@article{dai2024mobile,
  author = {Dai, Tianwei and Vijayakrishnan, Sriram and Szczypi{\'n}ski, Filip T. and Ayme, Jean-Fran{\c{c}}ois and Simaei, Ehsan and Fellowes, Thomas and Clowes, Rob and Kotopanov, Lyubomir and Shields, Caitlin E. and Zhou, Zhengxue and Ward, John W. and Cooper, Andrew I.},
  doi = {10.1038/s41586-024-08173-7},
  journal = {Nature},
  number = {8040},
  pages = {890--897},
  title = {Autonomous Mobile Robots for Exploratory Synthetic Chemistry},
  volume = {635},
  year = {2024}
}

@article{tom2024sdlreview,
  author = {Tom, Gary and Schmid, Stefan P. and Baird, Sterling G. and Cao, Yang and Darvish, Kourosh and Hao, Han and Lo, Stanley and Pablo-Garc{\'i}a, Sergio and Rajaonson, Ella M. and Skreta, Marta and Yoshikawa, Naruki and Corapi, Samantha and Akkoc, Gun Deniz and Strieth-Kalthoff, Felix and Seifrid, Martin and Aspuru-Guzik, Al{\'a}n},
  doi = {10.1021/acs.chemrev.4c00055},
  journal = {Chemical Reviews},
  number = {16},
  pages = {9633--9732},
  title = {Self-Driving Laboratories for Chemistry and Materials Science},
  volume = {124},
  year = {2024}
}

@article{qin2025uitars,
  author = {Qin, Yujia and Ye, Yining and Fang, Junjie and Wang, Haoming and Liang, Shihao and Tian, Shizuo and Zhang, Junda and Li, Jiahao and Li, Yunxin and Huang, Shijue and Zhong, Wanjun and Li, Kuanye and Yang, Jiale and Miao, Yu and Lin, Woyu and Liu, Longxiang and Jiang, Xu and Ma, Qianli and Li, Jingyu and Xiao, Xiaojun and Cai, Kai and Li, Chuang and Zheng, Yaowei and Jin, Chaolin and Li, Chen and Zhou, Xiao and Wang, Minchao and Chen, Haoli and Li, Zhaojian and Yang, Haihua and Liu, Haifeng and Lin, Feng and Peng, Tao and Liu, Xin and Shi, Guang},
  journal = {arXiv preprint arXiv:2501.12326},
  title = {{UI-TARS}: Pioneering Automated {GUI} Interaction with Native Agents},
  year = {2025}
}

@inproceedings{bonatti2024waa,
  author = {Bonatti, Rogerio and Zhao, Dan and Bonacci, Francesco and Dupont, Dillon and Abdali, Sara and Li, Yinheng and Lu, Yadong and Wagle, Justin and Koishida, Kazuhito and Bucker, Arthur and Jang, Lawrence Keunho and Hui, Zheng},
  booktitle = {ICML 2025},
  title = {{Windows Agent Arena}: Evaluating Multi-Modal {OS} Agents at Scale},
  year = {2025}
}

@inproceedings{sun2026scienceboard,
  author = {Sun, Qiushi and Liu, Zhoumianze and Ma, Chang and Ding, Zichen and Xu, Fangzhi and Yin, Zhangyue and Zhao, Haiteng and Wu, Zhenyu and Cheng, Kanzhi and Liu, Zhaoyang and Wang, Jianing and Li, Qintong and Tang, Xiangru and Xie, Tianbao and Feng, Xiachong and Li, Xiang and Kao, Ben and Wang, Wenhai and Qi, Biqing and Kong, Lingpeng and Wu, Zhiyong},
  booktitle = {ICLR 2026},
  title = {{ScienceBoard}: Evaluating Multimodal Autonomous Agents in Realistic Scientific Workflows},
  year = {2026}
}

@article{deng2026owlauraid,
  author = {Deng, Han and Zou, Anqi and Zhang, Hanling and Fei, Ben and Zhang, Chengyu and Wang, Haobo and Guo, Xinru and Li, Zhenyu and Wang, Xuzhu and Yang, Peng and Zhang, Fujian and Guo, Weiyu and Shao, Xiaohong and Liu, Zhaoyang and Tang, Shixiang and Wang, Zhihui and Ouyang, Wanli},
  journal = {arXiv preprint arXiv:2603.29828},
  title = {{Owl-AuraID} 1.0: An Intelligent System for Autonomous Scientific Instrumentation and Scientific Data Analysis},
  year = {2026}
}

@inproceedings{xu2025agenttrek,
  author = {Xu, Yiheng and Lu, Dunjie and Shen, Zhennan and Wang, Junli and Wang, Zekun and Mao, Yuchen and Xiong, Caiming and Yu, Tao},
  booktitle = {ICLR 2025},
  title = {{AgentTrek}: Agent Trajectory Synthesis via Guiding Replay with Web Tutorials},
  year = {2025}
}

@inproceedings{su2025learnbyinteract,
  author = {Su, Hongjin and Sun, Ruoxi and Yoon, Jinsung and Yin, Pengcheng and Yu, Tao and Ar{\i}k, Sercan {\"O}.},
  booktitle = {ICLR 2025},
  title = {{Learn-by-interact}: A Data-Centric Framework For Self-Adaptive Agents in Realistic Environments},
  year = {2025}
}

@inproceedings{zheng2023judging,
  author = {Zheng, Lianmin and Chiang, Wei-Lin and Sheng, Ying and Zhuang, Siyuan and Wu, Zhanghao and Zhuang, Yonghao and Lin, Zi and Li, Zhuohan and Li, Dacheng and Xing, Eric P. and Zhang, Hao and Gonzalez, Joseph E. and Stoica, Ion},
  booktitle = {NeurIPS 2023},
  title = {Judging {LLM}-as-a-Judge with {MT-Bench} and {Chatbot Arena}},
  year = {2023}
}

@inproceedings{pan2024autonomous,
  author = {Pan, Jiayi and Zhang, Yichi and Tomlin, Nicholas and Zhou, Yifei and Levine, Sergey and Suhr, Alane},
  booktitle = {COLM 2024},
  title = {Autonomous Evaluation and Refinement of Digital Agents},
  year = {2024}
}

@inproceedings{hanai2024arim,  
    title = {{ARIM-mdx Data System}: Towards a Nationwide Data Platform for Materials Science},
    author = {Hanai, Masatoshi and Ishikawa, Ryo and Kawamura, Mitsuaki and Ohnishi, Masato and Takenaka, Norio and Nakamura, Kou and Matsumura, Daiju and 
        Fujikawa, Seiji and Sakamoto, Hiroki and Ochiai, Yukinori and Okane, Tetsuo and Kuroki, Shin-Ichiro and Yamada, Atsuo and Suzumura, Toyotaro and
        Shiomi, Junichiro and Tarua, Kenjiro and Mita, Yoshio and Shibata, Naoya and Ikuhara, Yuichi},
    booktitle = {IEEE BigData 2024},
    year = {2024}
}

\clearpage
\setcounter{figure}{0}\renewcommand{\thefigure}{S\arabic{figure}}
\setcounter{table}{0}\renewcommand{\thetable}{S\arabic{table}}

\section{Supplementary Material}

\subsection{A. Related Work in Detail}

\begin{table*}[t]
\centering
\footnotesize
\setlength{\tabcolsep}{3pt}
\resizebox{\textwidth}{!}{%
\begin{tabular}{@{}llclll@{}}
\toprule
Work & Target & Computer use & How to access & Tasks & Reference \\
\midrule
\multicolumn{6}{@{}l}{\textbf{General-purpose computer use}} \\
\quad OSWorld & desktop applications & \checkmark & inside a VM & hand-built & \citealp{xie2024osworld}, NeurIPS \\
\quad WindowsAgentArena & desktop applications & \checkmark & inside a VM & hand-built & \citealp{bonatti2024waa}, ICML \\
\quad HIDAgent & personal devices & \checkmark & external keyboard, mouse & -- & \citealp{bigham2026hidagent}, UIST \\
\midrule
\multicolumn{6}{@{}l}{\textbf{Scientific software and laboratory instruments}} \\
\quad ScienceBoard & scientific applications & \checkmark & inside a VM & hand-built & \citealp{sun2026scienceboard}, ICLR \\
\quad LabOSBench & web instrument simulators & \checkmark & browser automation & hand-built & \citealp{zou2026labosbench}, arXiv \\
\quad AILA & real instrument software & -- & API & hand-built & \citealp{mandal2025aila}, Nat.\ Commun. \\
\quad TEM Agent & real instrument software & -- & API & -- & \citealp{wall2025temagent}, npj Comput.\ Mater. \\
\quad Owl-AuraID & real instrument software & \checkmark & GUI & -- & \citealp{deng2026owlauraid}, arXiv \\
\quad\textbf{This work} & \textbf{real instrument software} & \checkmark & \textbf{external keyboard, mouse} & \textbf{LLM-generated} & -- \\
\bottomrule
\end{tabular}}
\caption{The closest prior work, grouped into general-purpose computer use and laboratory work (VM: virtual machine).}
\label{tab:related}
\end{table*}

This work draws on three lines of research: self-driving laboratories, computer-use agents, and the evaluation of such agents. Each element of our setting has a precedent in one of them (Table~\ref{tab:related}), but to our knowledge this work is the first to combine them. It operates unmodified instrument software on an offline PC through an IP-KVM, and it measures task success from external recordings alone.

\paragraph{Self-driving laboratories and instrument access.} Self-driving laboratories access their instruments through programmable interfaces. This holds across generations of systems: self-driving laboratories \citep{szymanski2023alab} and LLM agents that plan and run experiments \citep{boiko2023coscientist,bran2024chemcrow}. LLM agents for individual instruments follow the same route. For example, they have driven an atomic force microscope through its Python API \citep{mandal2025aila} and microscope subsystems through tool servers \citep{wall2025temagent}. Even where robots share instruments with human users, those instruments are driven through APIs on networked PCs \citep{dai2024mobile}. A recent review identifies the lack of such interfaces on commercial instruments as a major barrier \citep{tom2024sdlreview}. Our work targets the instruments behind this barrier.

\paragraph{Computer-use agents.} Computer-use agents operate software through its GUI, which makes them applicable to instruments without programmable interfaces. They read screenshots and send mouse and keyboard events \citep{qin2025uitars}. Several works apply them to instrument software. LabOSBench \citep{zou2026labosbench} evaluates such agents on eight web simulators of instruments. Owl-AuraID \citep{deng2026owlauraid} operates real instrument software through its GUI and turns expert demonstrations into skills. These agents typically run on the controlled machine or access it over the network. HIDAgent \citep{bigham2026hidagent} removes this requirement on personal devices such as mobile phones and desktop computers, using an emulated keyboard and mouse with HDMI capture. We use the same kind of external interface to operate instrument PCs. While HIDAgent explores device-independent personal agents and new human--agent interaction scenarios, our work investigates the feasibility and limitations of autonomizing existing scientific infrastructure under hardware-only access constraints.

\paragraph{Evaluation of computer-use agents.} Benchmarks for computer-use agents rely on hand-built tasks and on access to the controlled machine. They run in virtual machines, where a script reads internal state to decide success \citep{xie2024osworld,bonatti2024waa,sun2026scienceboard}. Two lines of work relax these requirements. First, tasks have been generated automatically from tutorials or documentation, though mostly as training data \citep{xu2025agenttrek,su2025learnbyinteract}. Second, LLMs have been used as judges \citep{zheng2023judging}, including to decide whether an agent has completed a task \citep{pan2024autonomous}. We combine the two: generated tasks form the evaluation set, and an LLM judge takes the place of the state check.

\subsection{B. Implementation}

In software, the agent accesses the IP-KVM through two interfaces: a \emph{frame source} that returns the current screen and an \emph{input backend} that sends pointer and keyboard events. Because the agent depends only on these two, any device that supplies frames and accepts input events can replace the IP-KVM. Our implementation uses hardware IP-KVMs with a PiKVM-compatible HTTP API, which serves snapshots and accepts input events, and an agent loop built on the Claude Agent SDK. Models behind an OpenAI-compatible API use an equivalent loop of our own. The model sees screenshots downscaled to a long edge of 1280\,px, and its coordinates are mapped back to physical screen pixels before they are sent. In our setup, the channel adds about a quarter of a second per step, which is small against the latency of a model call but precludes control loops that need faster feedback. Median latencies on one IP-KVM (wired, $n=20$) are 33\,ms for a $1920{\times}1080$ JPEG snapshot, 16\,ms for the round trip of one input event, 215\,ms from an action to its appearance in a snapshot, and 33\,ms for downscaling.

\subsection{C. Examples of the Generated Tasks}

\begin{figure*}[t]
\centering
\includegraphics[width=\textwidth]{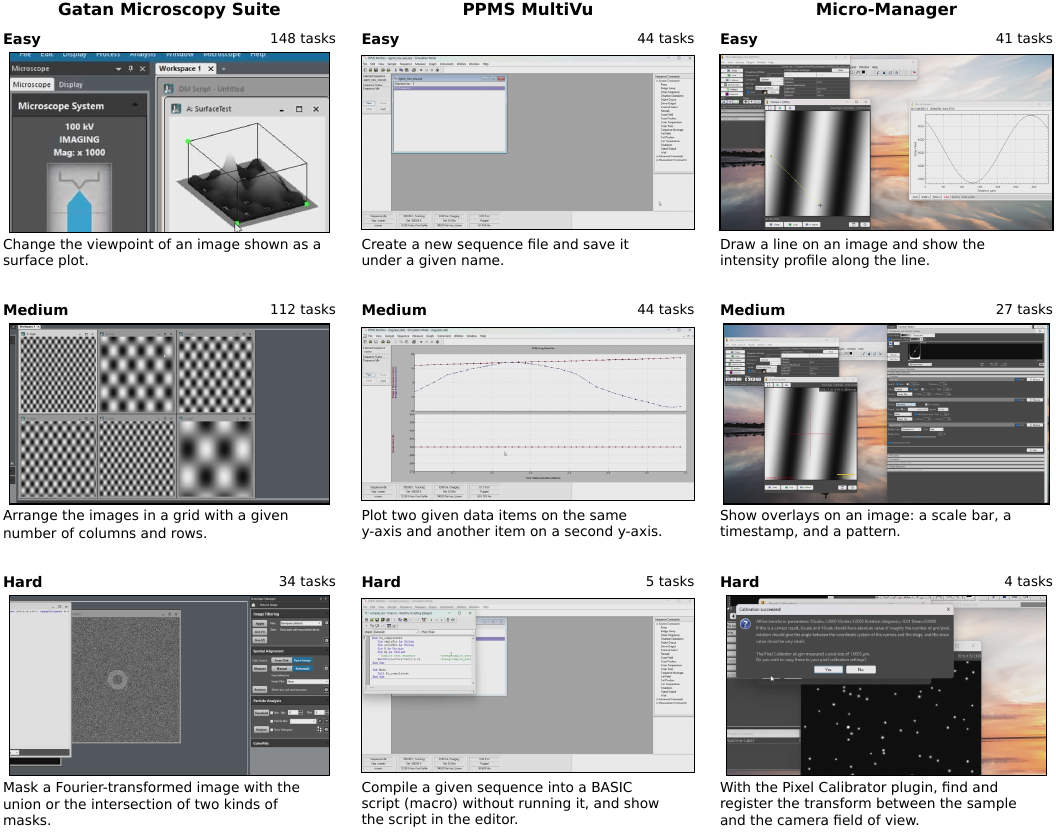}
\caption{Examples of the generated tasks, one for each application and each difficulty, with a screen from a run of Claude Opus 5.5. The number at the upper right of each panel is the number of tasks of that difficulty in the application.}
\label{fig:tasks}
\end{figure*}

Figure~\ref{fig:tasks} shows one generated task for each application and each difficulty.

\subsection{D. Failures by Main Cause}

Table~\ref{tab:causes} lists the failures by main cause, with the median number of keyboard and mouse actions of a failed run.

\begin{table}[t]
\centering
\small
\begin{tabular}{lrrrr}
\toprule
 & \multicolumn{2}{c}{Claude} & \multicolumn{2}{c}{GLM} \\
\cmidrule(lr){2-3}\cmidrule(lr){4-5}
Main cause & Runs & Actions & Runs & Actions \\
\midrule
Function not found & 11 & 92 & 8 & 192 \\
Limit reached & 2 & 72 & 82 & 139 \\
Wrong value or target & 4 & 64 & 22 & 98 \\
GUI input failed & 2 & 34 & 5 & 141 \\
Result not visible & 0 & -- & 9 & 128 \\
Other & 4 & 33 & 4 & 7 \\
\midrule
All failures & 23 & 82 & 130 & 132 \\
\bottomrule
\end{tabular}
\caption{Failures by main cause, with the median number of keyboard and mouse actions.}
\label{tab:causes}
\end{table}

\subsection{E. Results of Each Judge}

Three models judged the runs: Claude Opus 5.5, Claude Fable 5.2, and DeepSeek-V4.1-Flash. Each judge received the same instructions and the same screenshots, and followed the same two steps. Defective tasks were removed for each judge separately, so the number of tasks differs between the judges. Table~\ref{tab:judges} shows the success rates.

\begin{table}[t]
\centering
\footnotesize
\setlength{\tabcolsep}{3pt}
\begin{tabular}{@{}llrrr@{}}
\toprule
 & & \multicolumn{3}{c}{Success (\%) by judge} \\
\cmidrule(l){3-5}
Agent & Application & Opus 5.5 & Fable 5.2 & DeepSeek \\
\midrule
Claude & Gatan Microscopy Suite & 94.2 & 95.8 & 91.7 \\
 & PPMS MultiVu & 96.8 & 97.7 & 91.6 \\
 & Micro-Manager & 95.8 & 98.6 & 98.6 \\
 & All applications & 95.0 & 96.6 & 92.7 \\
\addlinespace
GLM & Gatan Microscopy Suite & 64.6 & 69.8 & 64.4 \\
 & PPMS MultiVu & 84.9 & 87.5 & 89.5 \\
 & Micro-Manager & 83.3 & 86.1 & 85.7 \\
 & All applications & 71.7 & 75.9 & 72.6 \\
\midrule
\multicolumn{2}{@{}l}{Tasks kept} & 459 & 448 & 468 \\
\bottomrule
\end{tabular}
\caption{Success rates with each of the three judges. The main text discusses the results of Opus 5.5.}
\label{tab:judges}
\end{table}

\subsection{F. Use of AI Agents}

An AI agent (Claude Code with Claude Opus 5.5 and Claude Fable 5.2) was used throughout this work under the authors' direction. It wrote the scripts that ran the experiments, monitored the runs, computed the statistics, and drew figures. It also drafted and revised the text of this paper and searched the literature. The authors conceived the research, decided the experiments, the claims, and the structure of the paper, reviewed and edited every section, and take full responsibility for its content.

\end{document}